\documentclass[10pt,twocolumn,letterpaper]{article}
\usepackage[pagenumbers]{cvpr}

\usepackage{colortbl}
\usepackage{multirow}
\usepackage{pifont}
\definecolor{tablegroup}{HTML}{E4F1F8}
\definecolor{tablebackward}{HTML}{FFF8E5}
\definecolor{tablerealtime}{HTML}{EAF5E9}
\definecolor{tableforward}{HTML}{FBECE3}
\definecolor{tableyes}{RGB}{0,170,0}
\definecolor{tableno}{RGB}{220,0,0}

\usepackage{placeins}

\definecolor{cvprblue}{rgb}{0.21,0.49,0.74}
\usepackage[pagebackref,breaklinks,colorlinks,allcolors=cvprblue]{hyperref}
\hypersetup{
    pdftitle={StreamReason: Observer-Centric Streaming Reasoning over Persistent Spatial Memory},
    pdfauthor={Guangyu Chen, Qiwei Liang, Shaolong Zhu, Yifan Xie, Ruicheng Zhang, Wenhao Zhang, Renjing Xu, Wenbo Ding}
}

\title{StreamReason: Observer-Centric Streaming Reasoning\\
over Persistent Spatial Memory}

\author{%
    Guangyu Chen$^{1*}$\quad Qiwei Liang$^{2*}$\quad
    Shaolong Zhu$^{1*}$\quad Yifan Xie$^{1}$\\
    Ruicheng Zhang$^{1}$\quad Wenhao Zhang$^{3}$\quad
    Renjing Xu$^{2\dagger}$\quad Wenbo Ding$^{1\dagger}$\\[5pt]
    {\normalsize $^{1}$Tsinghua University\quad
    $^{2}$The Hong Kong University of Science and Technology (Guangzhou)\quad
    $^{3}$Peking University}\\[2pt]
    {\small $^{*}$Equal contribution\qquad $^{\dagger}$Corresponding authors}%
}

\begin{document}
\AddToHookNext{cmd/@maketitle/after}{\noindent\begin{minipage}{\textwidth}
    \centering
    \captionsetup{type=figure}
    \includegraphics[width=\linewidth]{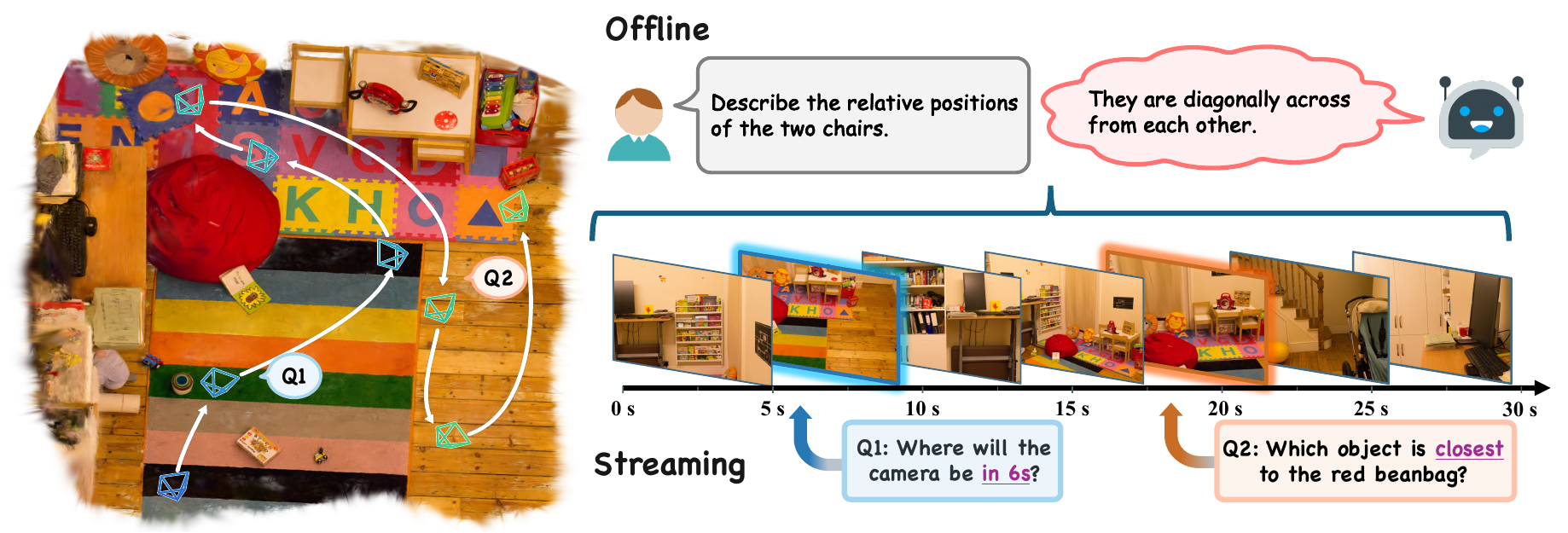}
    \caption{Offline and streaming spatial understanding. Offline queries use a complete video, whereas streaming queries arrive during observation and may require subsequent frames to resolve changes relative to the observer.}
    \label{fig:teaser}
\end{minipage}\par
\vspace{\dbltextfloatsep}
}
\maketitle
\begin{abstract}
Streaming spatial understanding requires models to accumulate scene information as video frames continuously arrive and to reason under changing observer viewpoints and temporal contexts. However, repeated observations increase redundancy in historical representations, while accumulated spatial information must be transformed into inputs suited to the current observer. We present StreamReason, a framework for streaming spatial understanding that combines persistent spatial storage in a world coordinate frame with observer- and time-conditioned readout. StreamReason uses 3D geometry to associate observations across frames, fuses visual semantics in a capacity-limited spatial map, and maintains compact records of observation and revisit times. Map updates proceed independently of the question. At each decision, StreamReason re-encodes all retained entries for the current viewpoint and temporal context, using the latest map to decide whether to continue observing or answer. StreamReason achieves state-of-the-art performance on Stream3D-Bench and competitive results on VSI-Bench while using approximately 81\% fewer visual input tokens.
\end{abstract}

\section{Introduction}
\label{sec:intro}

Visual systems for wearable assistants, augmented reality, and mobile robots need to understand their surroundings as video arrives and respond to user requests in a timely manner. Streaming video understanding provides a basis for such continuous interaction~\cite{videollmonline,dispider}. Many practical requests also involve three-dimensional space: in which direction is a previously observed object now located relative to the observer, how far is a target from the current position, and when was a target last observed? Maintaining spatial understanding over a stream can inform localization, navigation, and action selection, supporting ongoing interaction with the physical environment.

Prior work has advanced spatial understanding by augmenting visual semantics with geometric cues and spatial supervision~\cite{spatialvlm,spatialrgpt,zhang2026robostereo}. Unlike offline settings, where multiple views from the complete video can be considered jointly, streaming spatial understanding must operate on current and past observations as frames arrive (\cref{fig:teaser}). It therefore requires an incrementally maintained spatial state that can be reused for subsequent queries as the observer's viewpoint and temporal context change.

This transition raises two challenges in constructing and using spatial representations. First, how can spatial information be accumulated and reused at a manageable cost? The same region may be observed repeatedly as a stream progresses. If historical representations grow primarily with the number of observations, redundancy can increase the cost of both memory maintenance and subsequent reasoning. Spatial association and fusion should therefore consolidate repeated observations while preserving information needed by later queries.

Second, how can accumulated spatial state be converted into reasoning inputs for the current observer? World coordinates provide a common reference, but even in a static scene, camera motion can change object directions and distances relative to the observer. Historical observations also differ in their timing relative to the current decision and question arrival. To support current reasoning, reading the accumulated spatial state requires expressing spatial relations to the current camera together with observation times relative to the current time and question time.

We introduce \textbf{StreamReason}, a framework for streaming spatial understanding that stores spatial memory in a common world frame and re-encodes it for the current observer at each decision. The resulting map tokens combine fused visual semantics and world-position encoding with spatial relations to the current camera and observation times relative to the current time and question time. Consequently, even regions that are not observed again receive updated representations as the viewpoint or temporal context changes. These tokens are supplied with the question to a language model for spatial reasoning and the decision to continue observing or generate an answer.

StreamReason incrementally builds this capacity-limited map from incoming visual and geometric observations. Geometric association links observations across views, fusing repeated observations into shared entries. Each entry stores a fused semantic feature, a world position, and compact records of observation and revisit times. These records can provide implicit cues about observer motion. Current-frame observations update the map before readout, and its capacity bounds the map-token count at each decision.

We evaluate StreamReason on the streaming spatial understanding benchmark Stream3D-Bench and the offline spatial reasoning benchmark VSI-Bench, obtaining competitive performance on both. Ablations support observer-relative geometry and relative temporal encoding (\cref{tab:fusion_geometry}). The capacity-limited fused map improves all five component metrics over retaining all historical frames (\cref{tab:history}).

Our main contributions are as follows:
\begin{itemize}
    \item We propose an incremental spatial memory for streaming spatial understanding, using geometric association to fuse observations across frames while preserving observation-time summaries in a compact, reusable state.
    \item We introduce an observer- and time-conditioned readout that re-encodes persistent spatial memory for each streaming decision, aligning accumulated observations with the current viewpoint and temporal context.
    \item We achieve state-of-the-art performance on Stream3D-Bench and competitive results on VSI-Bench while using approximately 81\% fewer visual input tokens.
\end{itemize}

\begin{figure*}[t]
    \centering
    \includegraphics[width=\textwidth]{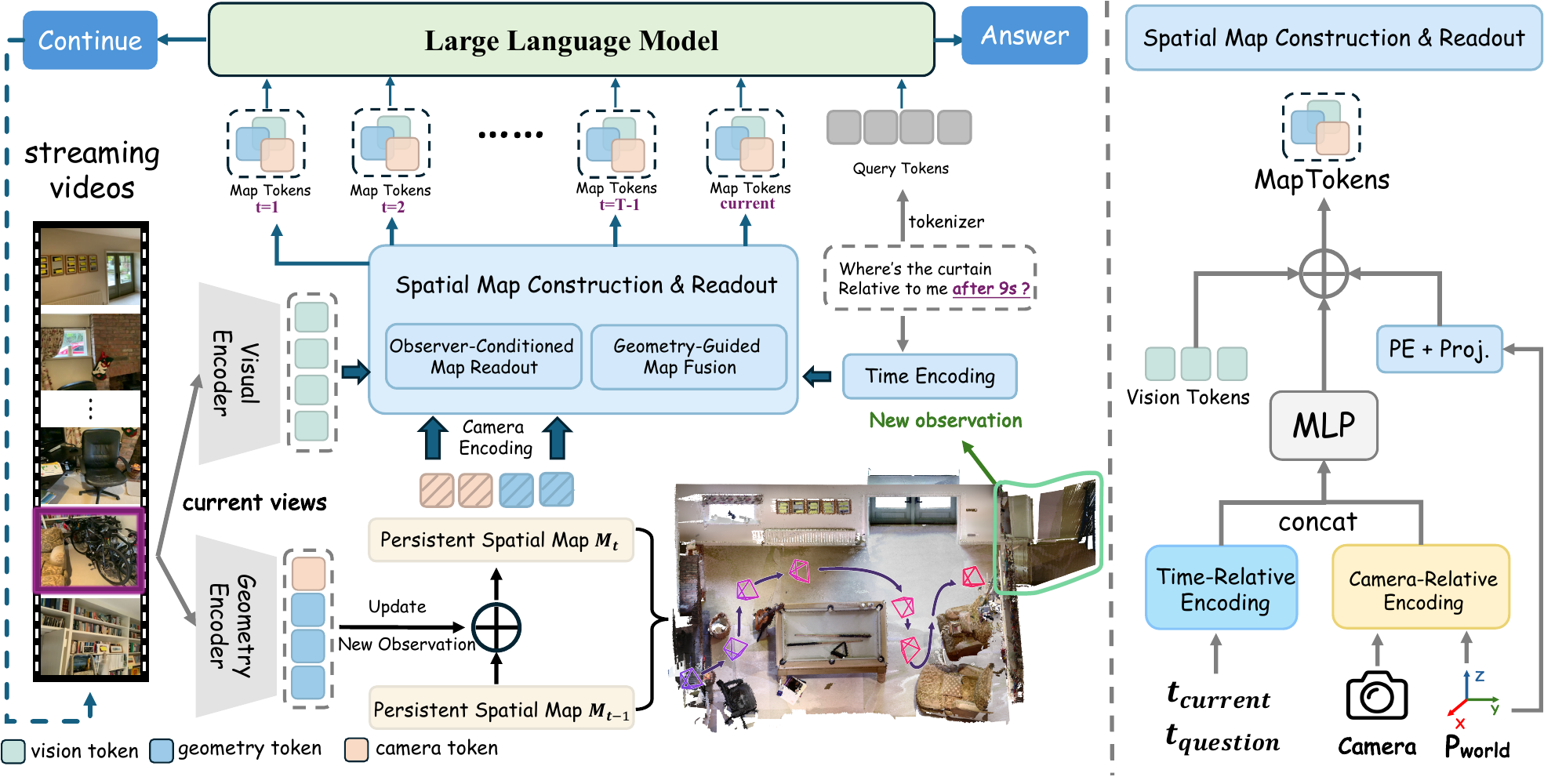}
    \caption{Overview of StreamReason. Incoming frames update a persistent world-frame map using visual and geometric observations. At each decision, only the latest accumulated map is re-encoded using the current camera pose, current time, and question time, and its tokens are provided with the question to the language model. The map-token groups at different times depict successive decisions. Right: each map token combines fused visual semantics, camera-relative geometry, temporal information, and world-position encoding.}
    \label{fig:overview}
\end{figure*}

\section{Related work}
\label{sec:related}
\begin{table}[t]
    \centering
    \caption{Comparison of representative methods.}
    \label{tab:related_comparison}
    \begingroup
    \footnotesize
    \newcommand{\relatedyes}{\textcolor{tableyes}{\ding{51}}}
    \newcommand{\relatedno}{\textcolor{tableno}{\ding{55}}}
    \newcommand{\relatedheader}[1]{\begin{tabular}[c]{@{}c@{}}#1\end{tabular}}
    \setlength{\tabcolsep}{2pt}
    \begin{tabular*}{\columnwidth}{@{\extracolsep{\fill}}lccccc@{}}
        \toprule
        \textbf{Method} & Venue & \relatedheader{History\\Fusion} & \relatedheader{Proactive\\Response} & \relatedheader{Observer-\\Cond.\\Readout} & \relatedheader{Time-\\Cond.\\Readout} \\
        \midrule
        VideoLLM-online & CVPR'24 & \relatedno & \relatedyes & \relatedno & \relatedno \\
        Flash-VStream & ICCV'25 & \relatedyes & \relatedno & \relatedno & \relatedno \\
        Dispider & CVPR'25 & \relatedyes & \relatedyes & \relatedno & \relatedno \\
        Spatial-MLLM & NeurIPS'25 & \relatedno & \relatedno & \relatedno & \relatedno \\
        Cog3DMap~\cite{cog3dmap} & arXiv'26 & \relatedyes & \relatedno & \relatedno & \relatedno \\
        Stream3D-VLM & ECCV'26 & \relatedno & \relatedyes & \relatedno & \relatedno \\
        DirectMe~\cite{directme} & ICML'26 & \relatedyes & \relatedno & \relatedyes & \relatedno \\
        \midrule
        \textbf{Ours} & --- & \relatedyes & \relatedyes & \relatedyes & \relatedyes \\
        \bottomrule
    \end{tabular*}
    \endgroup
\end{table}

\paragraph{Streaming video understanding.}
Streaming video understanding balances causal processing with historical evidence. Memory mechanisms extend temporal context~\cite{moviechat,malmm,wang2026subjectanchor}, while hierarchical storage preserves information at different scales~\cite{streamchat,zhang2026kvpo}. Flash-VStream combines compressed temporal context with high-resolution keyframe memory, using separate frame and question handlers for asynchronous processing~\cite{flashvstream2025}. Token compression~\cite{timechatonline,fluxmem}, cache management~\cite{streammem,streamingvlm}, and adaptive retrieval~\cite{streamrag,streamscout,he2026semantic} reduce history-access costs. Temporally aligned training supports continuous interaction~\cite{livecc}; LiveStar verifies earlier responses against incoming frames and suppresses redundant outputs through response-silence decoding~\cite{livestar}. Benchmarks assess online and time-sensitive understanding~\cite{streamingbench,ovobench}. These advances address retention and response timing, but retaining history alone does not establish spatial correspondence across viewpoints. StreamReason consolidates repeated observations through incremental geometric fusion while preserving compact temporal records.

\paragraph{Spatial understanding.}
Learned reconstruction and matching provide geometric cues~\cite{dust3r,mast3r,vggt}, which language models incorporate through multiview features, 3D positions, or reconstruction-derived representations~\cite{video3dllm,spatialmllm,vgllm,vlm3r}. Spatial memories aggregate observations across views and time~\cite{conceptfusion,vlm2,mem3dllm,spacemindpp}; online updates~\cite{onlinesi,spatialttt,stream3dvlm} and observer-relative representations~\cite{loc3rvlm,dkvlm,egoalign} address evolving observations and viewpoints. VSI-Bench~\cite{vsibench} assesses offline scene-level spatial reasoning, whereas Stream3D-Bench~\cite{stream3dvlm} measures streaming answer quality and timing. These settings motivate continual integration and repeated readout under changing viewpoints and temporal contexts. StreamReason combines a capacity-limited, geometrically fused map with readout conditioned on the current camera pose, current time, and question time.

\section{Method}
\label{sec:method}

StreamReason accumulates a persistent world-frame map and conditions its readout on the current observer and time for spatial reasoning and response decisions (\cref{fig:overview}).

\subsection{Task formulation and observations}
\label{sec:formulation}

Given video frames $\{I_t\}_{t\geq 0}$ with timestamps $\tau_t$, StreamReason updates its map and geometric state from the first frame onward, including frames before the question arrives. A question $Q$ arrives at $\tau_q$. At each decision time $\tau_t\geq\tau_q$, the model uses only observations up to and including $I_t$ to decide whether to continue observing or generate an answer.

For each frame $I_t$, the Qwen2.5-VL visual encoder~\cite{qwen25vl} extracts semantic features $F_t\in\mathbb R^{N_t\times d}$, with $N_t$ tokens of dimension $d$. CUT3R~\cite{cut3r} predicts 3D positions $P_t\in\mathbb R^{N_t\times3}$, confidence scores $C_t\in\mathbb R^{N_t}$, and the camera pose $T_t\in\mathrm{SE}(3)$, while updating its fixed-size recurrent state $h_t$ from $h_{t-1}$. At a fixed input resolution, this recurrent update keeps state storage and per-frame computation independent of stream length. Positions and confidences are aligned to the visual token grid. Each visual token of $I_t$, together with its 3D position and confidence, forms a token-level observation. The pose maps camera coordinates to world coordinates, with the camera coordinate frame of $I_0$ serving as the world frame. The accumulated map $\mathcal M_t$ and geometric state $h_t$ persist across frames. Map updates do not depend on the question; $\tau_q$ enters only at readout.

\subsection{Persistent world-frame spatial memory}
\label{sec:map}

Each map entry $m_i$ aggregates token-level observations associated by their predicted 3D positions and represents a local scene region rather than a predefined object instance. It stores a fused semantic feature $\mathbf f_i\in\mathbb R^d$, a world position $\mathbf p_i\in\mathbb R^3$, and the number of observing frames $n_i$. Its temporal summary $\mathcal T_i$ records the first and most recent observation times and recent visit intervals, preserving observation history alongside fused scene content.

We discard observations with invalid coordinates or low geometric confidence. Each remaining observation is matched to its nearest entry in $\mathcal M_{t-1}$ if their Euclidean distance in world coordinates is below $\epsilon_t$; otherwise, it creates a new entry. The threshold $\epsilon_t$ scales with the joint spatial extent of the previous map and current valid observations. Confidence is used for filtering, while association depends on distance. For an entry receiving multiple observations within one frame, we first average their features and positions, then update each stored quantity as
\begin{equation}
\begin{aligned}
\mathbf x_i^{t}&=\frac{w_i\mathbf x_i^{t-1}+\bar{\mathbf x}_{i,t}}{w_i+1},\\
w_i&=\min(n_i^{t-1},w_{\max}),\qquad \mathbf x\in\{\mathbf f,\mathbf p\},
\end{aligned}
\label{eq:fusion}
\end{equation}
where $\bar{\mathbf x}_{i,t}$ is the within-frame mean and $w_{\max}$ caps the historical weight. Each matched entry increments its observation count once per frame. Capping the historical weight preserves the influence of new observations as the stream grows. These updates have no learned parameters.

Each entry keeps $L$ visit slots for its most recent intervals. An observation extends the latest interval if the gap from the preceding observation is at most five processed frames; a longer gap starts a new interval. Each valid slot records the interval's start and end times. Entries without new observations remain in memory. If the map exceeds $B_M$ entries, random sampling limits its size to this budget. Filtering and distance thresholds are given in \cref{sec:exp_setup}.

\subsection{Observer- and time-conditioned map readout}
\label{sec:encoding}

At each decision, every retained map entry is re-encoded using the current pose $T_t$, current time $\tau_t$, and question time $\tau_q$, including entries without new observations. For $T_t=[R_t\mid\mathbf c_t]$, where $R_t$ is the rotation matrix and $\mathbf c_t$ the world-space camera center, its current camera-frame position is
\begin{equation}
\mathbf p_{i,t}^{c}=R_t^\top(\mathbf p_i-\mathbf c_t).
\label{eq:camera}
\end{equation}
This position and its norm express observer-relative location and distance, while the world position provides a shared reference. Computing this transformation explicitly reduces the need to infer it from historical features within the language model.

Spatial content alone does not specify when a region was observed or revisited. We therefore retain temporal records and encode them using two references. The first observation and each visit interval's endpoints are encoded relative to $\tau_t$ to express recency; the first observation and latest visit end are also encoded relative to $\tau_q$ to locate observations before or after question arrival. For a currently observed entry, the latest visit end relative to $\tau_q$ gives elapsed time since the query, an explicit quantity for response decisions. We apply sinusoidal Fourier encoding $\gamma_\tau$ to each time difference, zero encodings for unused slots, and concatenate these encodings, slot-validity indicators, and $\log(1+n_i)$ into $\psi_\tau(\mathcal T_i,n_i;\tau_t,\tau_q)$. \Cref{sec:ablation_readout} compares this relative formulation with absolute-time inputs that also include the current decision time and question arrival time. The resulting geometric and temporal feature is
\begin{equation}
\boldsymbol\phi_{i,t}^{M}=
\left[\mathbf p_{i,t}^{c};\|\mathbf p_{i,t}^{c}\|_2;
\psi_\tau(\mathcal T_i,n_i;\tau_t,\tau_q)\right].
\label{eq:mapfeature}
\end{equation}
The map MLP $g_M$ projects this feature into the token space. We add its output and a world-position encoding to the fused semantic feature:
\begin{equation}
\mathbf z_{i,t}^{M}=\mathbf f_i+g_M(\boldsymbol\phi_{i,t}^{M})
+W_{\mathrm{world}}\gamma_x(\mathbf p_i),
\label{eq:maptoken}
\end{equation}
where $\gamma_x$ is a Fourier encoding of 3D world position and $W_{\mathrm{world}}$ is a learned linear projection. All three terms have dimension $d$. Re-encoding reflects changes in viewpoint and temporal context even without new observations, leaving stored world coordinates unchanged. Visit intervals link mapped regions to past observation times, while pose-conditioned readout locates them relative to the current camera. These signals combine temporal information from historical observations with spatial relations from the current viewpoint, providing spatiotemporal cues for reasoning about the observer's ego-motion.

Collecting the resulting map tokens as $Z_t^M$, we form $X_t$ by concatenating question embeddings $E_{\mathrm{text}}(Q)$ followed by $Z_t^M$, where $E_{\mathrm{text}}$ denotes the language model's token embedding layer. Each decision reads only the latest map, which includes valid current-frame observations; historical map versions are not concatenated. With one token per retained entry, the scene input is bounded by $B_M$, but total processing cost is not.

\begin{table*}[t]
    \centering
    \caption{Stream3D-Bench results at 1~FPS. NA/MCA/OEA denote numerical, multiple-choice, and open-ended answers. FT denotes fine-tuning on Stream3D-1M. ATA is answer-timing accuracy; TTFT is time to first token. The \colorbox[HTML]{FAD5AE}{best} and \colorbox[HTML]{FCEAD6}{second-best} available values in each metric are highlighted. Dashes indicate unreported values.}
    \label{tab:stream3d_results}
    \begingroup
    \footnotesize
    \definecolor{tablebest}{HTML}{FAD5AE}
    \definecolor{tablesecond}{HTML}{FCEAD6}
    \newcommand{\tablescore}[1]{\makebox[2em][r]{#1}}
    \setlength{\tabcolsep}{1.2pt}
    \begin{tabular*}{\textwidth}{@{\extracolsep{\fill}}r|c|ccc ccc ccc|cccc|c@{}}
        \toprule
        \multirow[c]{2}{*}[-\dimexpr(\aboverulesep+\belowrulesep+\cmidrulewidth)/2\relax]{\textbf{Methods}} & \multirow[c]{2}{*}[-\dimexpr(\aboverulesep+\belowrulesep+\cmidrulewidth)/2\relax]{Avg.$\uparrow$} & \multicolumn{3}{c}{\cellcolor{tablebackward}\textbf{Backward Tracing}} & \multicolumn{3}{c}{\cellcolor{tablerealtime}\textbf{Realtime Perception}} & \multicolumn{3}{c|}{\cellcolor{tableforward}\textbf{Forward Response}} & \multirow[c]{2}{*}[-\dimexpr(\aboverulesep+\belowrulesep+\cmidrulewidth)/2\relax]{\shortstack{Answer-\\Timing Acc.$\uparrow$}} & \multirow[c]{2}{*}[-\dimexpr(\aboverulesep+\belowrulesep+\cmidrulewidth)/2\relax]{\shortstack{TTFT\\Latency$\downarrow$}} & \multirow[c]{2}{*}[-\dimexpr(\aboverulesep+\belowrulesep+\cmidrulewidth)/2\relax]{\shortstack{End2End\\Latency$\downarrow$}} & \multirow[c]{2}{*}[-\dimexpr(\aboverulesep+\belowrulesep+\cmidrulewidth)/2\relax]{\shortstack{Memory\\Usage$\downarrow$}} & \multirow[c]{2}{*}[-\dimexpr(\aboverulesep+\belowrulesep+\cmidrulewidth)/2\relax]{\shortstack{Image\\Resolution}} \\
        \cmidrule(lr){3-5}\cmidrule(lr){6-8}\cmidrule(lr){9-11}
        & & NA & MCA & OEA & NA & MCA & OEA & NA & MCA & OEA & & & & & \\
        \midrule
        \rowcolor{tablegroup}[0pt][0pt]\multicolumn{16}{@{}l@{}}{\textit{Proprietary Models (API)}} \\
        GPT-4o & \tablescore{28.0} & \tablescore{10.5} & \tablescore{36.3} & \tablescore{24.9} & \tablescore{31.1} & \tablescore{34.8} & \tablescore{51.1} & \tablescore{10.2} & \tablescore{29.9} & \tablescore{23.0} & 55.9\% & \textemdash & \textemdash & \textemdash & 1296$\times$968 \\
        GPT-5 & \tablescore{35.0} & \tablescore{18.7} & \tablescore{44.1} & \tablescore{33.6} & \tablescore{38.0} & \tablescore{46.2} & \tablescore{52.8} & \tablescore{12.9} & \tablescore{30.6} & \tablescore{37.7} & 61.7\% & \textemdash & \textemdash & \textemdash & 1296$\times$968 \\
        \midrule
        \rowcolor{tablegroup}[0pt][0pt]\multicolumn{16}{@{}l@{}}{\textit{Open-source Models}} \\
        LLaVA-Video-7B & \tablescore{20.4} & \tablescore{12.7} & \tablescore{34.6} & \tablescore{11.4} & \tablescore{21.6} & \tablescore{28.6} & \tablescore{38.0} & \tablescore{10.2} & \tablescore{20.3} & \tablescore{6.5} & 55.5\% & 650ms & 2.84s & 25.8G & 1152$\times$768 \\
        InternVL3-8B & \tablescore{24.1} & \tablescore{22.1} & \tablescore{34.4} & \tablescore{6.8} & \tablescore{30.7} & \tablescore{31.2} & \tablescore{40.0} & \tablescore{18.3} & \tablescore{27.2} & \tablescore{5.9} & 19.8\% & 1034ms & 5.65s & 40.5G & 1024$\times$765 \\
        InternVL3.5-8B & \tablescore{27.0} & \tablescore{21.4} & \tablescore{36.2} & \tablescore{17.6} & \tablescore{28.2} & \tablescore{38.2} & \tablescore{42.4} & \tablescore{25.2} & \tablescore{25.8} & \tablescore{8.2} & 23.0\% & 1771ms & 6.72s & 43.1G & 1024$\times$765 \\
        Qwen2.5-VL-7B & \tablescore{22.5} & \tablescore{11.6} & \tablescore{36.3} & \tablescore{13.6} & \tablescore{23.1} & \tablescore{33.2} & \tablescore{39.4} & \tablescore{11.3} & \tablescore{28.4} & \tablescore{5.5} & 19.2\% & 325ms & 3.16s & 40.0G & 1008$\times$784 \\
        Qwen2.5-VL-32B & \tablescore{29.3} & \tablescore{14.1} & \tablescore{40.3} & \tablescore{35.7} & \tablescore{28.7} & \tablescore{37.6} & \tablescore{43.2} & \tablescore{22.4} & \tablescore{30.2} & \tablescore{11.5} & 35.2\% & 560ms & 5.87s & 91.6G & 1008$\times$784 \\
        Qwen3-VL-8B & \tablescore{19.0} & \tablescore{2.5} & \tablescore{33.2} & \tablescore{20.2} & \tablescore{16.0} & \tablescore{33.4} & \tablescore{28.4} & \tablescore{4.6} & \tablescore{24.7} & \tablescore{8.3} & 61.7\% & 150ms & 1.56s & 28.8G & 1024$\times$768 \\
        Qwen3-VL-32B & \tablescore{23.1} & \tablescore{4.9} & \tablescore{34.2} & \tablescore{35.9} & \tablescore{19.4} & \tablescore{32.0} & \tablescore{31.8} & \tablescore{7.3} & \tablescore{29.2} & \tablescore{13.5} & 66.4\% & 282ms & 3.22s & 65.5G & 1024$\times$768 \\
        \midrule
        \rowcolor{tablegroup}[0pt][0pt]\multicolumn{16}{@{}l@{}}{\textit{Streaming Dialogue VLMs}} \\
        VideoLLM-online-8B (FT) & \tablescore{34.6} & \tablescore{28.8} & \tablescore{40.9} & \tablescore{27.8} & \tablescore{31.3} & \tablescore{37.9} & \tablescore{44.6} & \tablescore{38.2} & \tablescore{32.7} & \tablescore{29.2} & 70.2\% & 120ms & 1.29s & 28.4G & 384$\times$384 \\
        Qwen2.5-VL-7B (FT) & \tablescore{47.8} & \tablescore{45.6} & \tablescore{56.6} & \tablescore{45.4} & \tablescore{45.7} & \tablescore{44.6} & \tablescore{48.7} & \tablescore{46.6} & \tablescore{57.4} & \tablescore{39.8} & 73.1\% & 106ms & 0.53s & 36.8G & 504$\times$392 \\
        Stream3D-VLM-4B & \tablescore{54.6} & \tablescore{58.1} & \tablescore{61.2} & \tablescore{45.2} & \tablescore{58.8} & \tablescore{57.3} & \tablescore{52.8} & \tablescore{55.3} & \tablescore{60.6} & \tablescore{41.9} & 75.4\% & \cellcolor{tablesecond}43ms & \cellcolor{tablesecond}0.24s & \cellcolor{tablesecond}20.7G & 504$\times$392 \\
        Stream3D-VLM-8B & \cellcolor{tablesecond}\tablescore{58.8} & \cellcolor{tablesecond}\tablescore{59.8} & \cellcolor{tablesecond}\tablescore{67.9} & \cellcolor{tablesecond}\tablescore{50.5} & \cellcolor{tablesecond}\tablescore{61.4} & \cellcolor{tablesecond}\tablescore{61.5} & \cellcolor{tablesecond}\tablescore{54.3} & \cellcolor{tablesecond}\tablescore{58.1} & \cellcolor{tablesecond}\tablescore{66.7} & \cellcolor{tablesecond}\tablescore{49.4} & \cellcolor{tablesecond}86.7\% & 62ms & 0.39s & 36.6G & 504$\times$392 \\
        \midrule
        \textbf{StreamReason-4B (ours)} & \cellcolor{tablebest}\tablescore{75.6} & \cellcolor{tablebest}\tablescore{68.1} & \cellcolor{tablebest}\tablescore{84.8} & \cellcolor{tablebest}\tablescore{67.7} & \cellcolor{tablebest}\tablescore{73.8} & \cellcolor{tablebest}\tablescore{84.4} & \cellcolor{tablebest}\tablescore{63.0} & \cellcolor{tablebest}\tablescore{77.5} & \cellcolor{tablebest}\tablescore{88.5} & \cellcolor{tablebest}\tablescore{72.7} & \cellcolor{tablebest}96.2\% & \cellcolor{tablebest}32ms & \cellcolor{tablebest}0.22s & \cellcolor{tablebest}12.7G & 512$\times$384 \\
        \bottomrule
    \end{tabular*}
    \endgroup
\end{table*}

\subsection{Training and streaming inference}
\label{sec:training}

\paragraph{Joint decision and generation objective.}
The instruction-tuned Qwen2.5-VL language model processes $X_t$ with causal self-attention and a shared vocabulary head for decisions and answers. Following Stream3D-VLM~\cite{stream3dvlm}, each training example targets a comma ($v_{\mathrm{wait}}$) to continue observing, or a newline ($v_{\mathrm{ans}}$) followed by an answer. $\mathcal L_{\mathrm{dec}}$ averages decision cross-entropy over decision-supervised examples. $\mathcal L_{\mathrm{ans}}$ averages token cross-entropy over answer and end-of-sequence positions in examples targeting $v_{\mathrm{ans}}$, conditioned on $X_t$, $v_{\mathrm{ans}}$, and preceding answer tokens. We optimize the following objective
\begin{equation}
\mathcal L=\lambda_{\mathrm{dec}}\mathcal L_{\mathrm{dec}}
+\mathcal L_{\mathrm{ans}},
\label{eq:loss}
\end{equation}
with $\lambda_{\mathrm{dec}}=2$. No supervised loss is applied to the input text or map-token positions. We freeze the Qwen2.5-VL visual encoder and CUT3R, exclude map updates from gradient computation, and jointly train $g_M$, $W_{\mathrm{world}}$, and all parameters of the language model.

\paragraph{Streaming inference.}
Starting from an empty map and initialized CUT3R state, we encode and incorporate each incoming frame (\cref{sec:formulation,sec:map}). After question arrival, each decision re-encodes the map, constructs $X_t$, and runs a new language-model forward pass. Predicting $v_{\mathrm{wait}}$ advances to the next frame; any other token starts autoregressive answering. If waiting continues until video end, the model answers from the final map. Because map tokens are re-encoded, their key-value caches are not reused across decisions; caching is used only within answer generation.

\section{Experiments}
\label{sec:experiments}

\subsection{Experimental setup}
\label{sec:exp_setup}

\paragraph{Training data.}
Following the data setup of Stream3D-VLM~\cite{stream3dvlm}, we train StreamReason on Stream3D-1M and VSI-590K~\cite{cambrians}. Stream3D-1M contains 1,003,203 question--answer pairs from 5,154 scans in the training splits of ScanNet~\cite{scannet}, ScanNet++~\cite{scannetpp}, and ARKitScenes~\cite{arkitscenes}. Its construction combines metadata-based question generation with temporally grounded transfer and verification of offline questions, providing explicit query and answer timestamps. These annotations support learning both answer content and response timing as visual evidence accumulates. VSI-590K supplies complementary spatial reasoning supervision.

\begin{figure}[!b]
    \centering
    \includegraphics[width=\columnwidth]{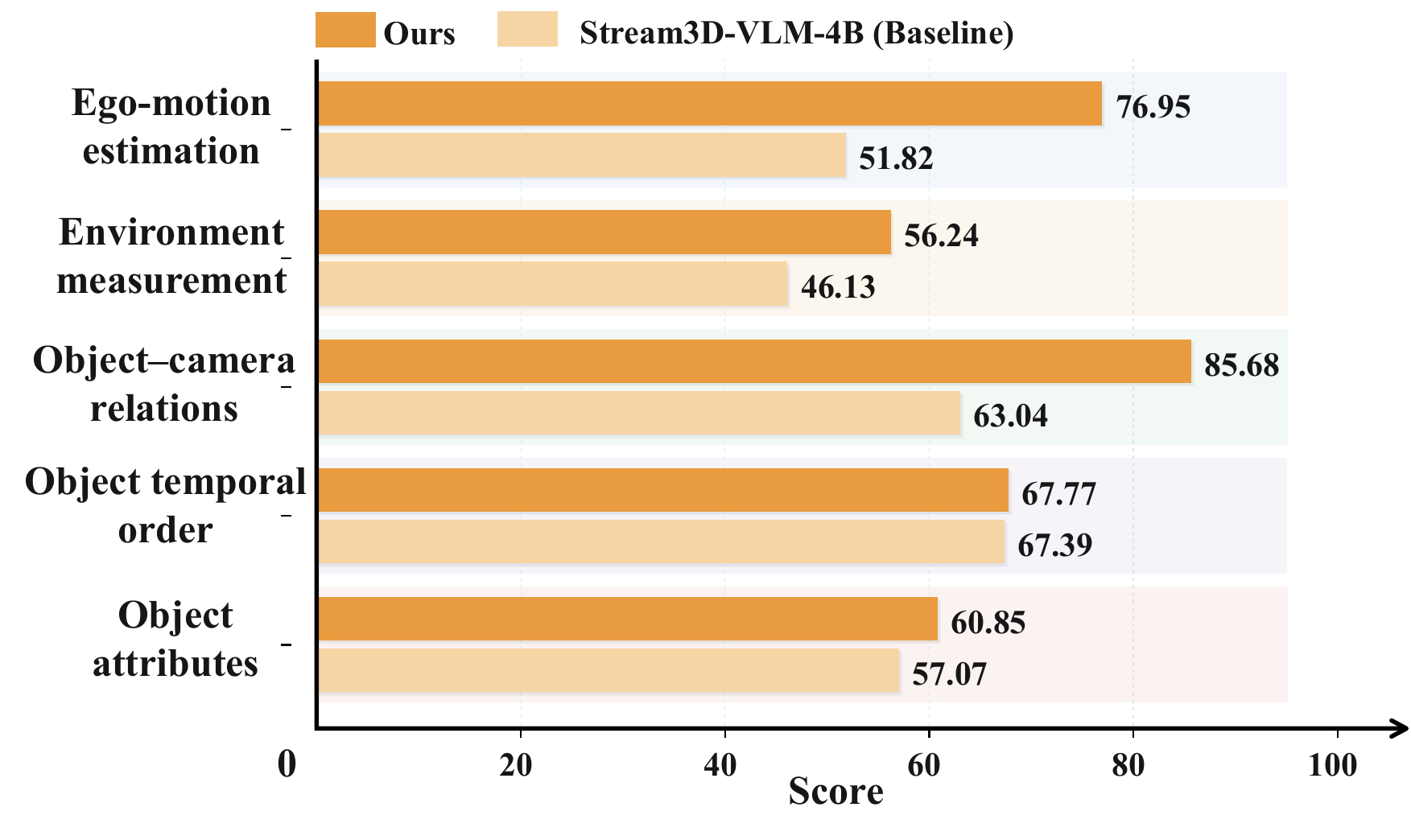}
    \caption{Comparison on the five Stream3D-Bench dimensions.}
    \label{fig:dimensions}
\end{figure}

\begin{table*}[t]
    \centering
    \caption{VSI-Bench results. Avg. is the eight-task mean; Online indicates support for streaming inference.}
    \label{tab:vsi_results}
    \begingroup
    \footnotesize
    \definecolor{tablebest}{HTML}{FAD5AE}
    \definecolor{tablesecond}{HTML}{FCEAD6}
    \definecolor{tablenumerical}{HTML}{FDF0E4}
    \definecolor{tablemultiplechoice}{HTML}{FEFDE8}
    \newcommand{\tablescore}[1]{\makebox[2em][r]{#1}}
    \setlength{\tabcolsep}{3.5pt}
    \begin{tabular*}{\textwidth}{@{\extracolsep{\fill}}rc|c|cccc cccc@{}}
        \toprule
        \multirow[c]{2}{*}[-\dimexpr(\aboverulesep+\belowrulesep+\cmidrulewidth)/2\relax]{\textbf{Methods}} & \multirow[c]{2}{*}[-\dimexpr(\aboverulesep+\belowrulesep+\cmidrulewidth)/2\relax]{Online} & \multirow[c]{2}{*}[-\dimexpr(\aboverulesep+\belowrulesep+\cmidrulewidth)/2\relax]{Avg.$\uparrow$} & \multicolumn{4}{c}{\cellcolor{tablenumerical}\textbf{Numerical Answer}} & \multicolumn{4}{>{\columncolor{tablemultiplechoice}[\tabcolsep][0pt]}c@{}}{\textbf{Multiple-Choice Answer}} \\
        \cmidrule(lr){4-7}\cmidrule(lr){8-11}
        & & & Obj. Cnt. & Abs. Dist. & Obj. Size & Room Size & Rel. Dist. & Rel. Dir. & Route Plan & Appr. Order \\
        \midrule
        \rowcolor{tablegroup}[0pt][0pt]\multicolumn{11}{@{}l@{}}{\textit{Proprietary Models (API)}} \\
        GPT-4o & \textcolor{tableno}{\ding{55}} & \tablescore{34.0} & \tablescore{46.2} & \tablescore{5.3} & \tablescore{43.8} & \tablescore{38.2} & \tablescore{37.0} & \tablescore{41.3} & \tablescore{31.5} & \tablescore{28.5} \\
        Gemini-1.5 Pro & \textcolor{tableno}{\ding{55}} & \tablescore{45.4} & \tablescore{56.2} & \tablescore{30.9} & \tablescore{64.1} & \tablescore{43.6} & \tablescore{51.3} & \tablescore{46.3} & \tablescore{36.0} & \tablescore{34.6} \\
        Gemini-2.5 Pro & \textcolor{tableno}{\ding{55}} & \tablescore{51.5} & \tablescore{43.8} & \tablescore{34.9} & \tablescore{64.3} & \tablescore{42.8} & \cellcolor{tablesecond}\tablescore{61.1} & \tablescore{47.8} & \cellcolor{tablesecond}\tablescore{45.9} & \tablescore{71.3} \\
        \midrule
        \rowcolor{tablegroup}[0pt][0pt]\multicolumn{11}{@{}l@{}}{\textit{Open-source Models}} \\
        LongVILA-8B & \textcolor{tableno}{\ding{55}} & \tablescore{21.6} & \tablescore{29.1} & \tablescore{9.1} & \tablescore{16.7} & \tablescore{0.0} & \tablescore{29.6} & \tablescore{30.7} & \tablescore{32.5} & \tablescore{25.5} \\
        VILA-1.5-40B & \textcolor{tableno}{\ding{55}} & \tablescore{31.2} & \tablescore{22.4} & \tablescore{24.8} & \tablescore{48.7} & \tablescore{22.7} & \tablescore{40.5} & \tablescore{25.7} & \tablescore{31.5} & \tablescore{32.9} \\
        Qwen2.5-VL-7B & \textcolor{tableno}{\ding{55}} & \tablescore{31.2} & \tablescore{40.9} & \tablescore{14.8} & \tablescore{43.4} & \tablescore{10.7} & \tablescore{38.6} & \tablescore{38.5} & \tablescore{33.0} & \tablescore{29.8} \\
        Qwen2.5-VL-72B & \textcolor{tableno}{\ding{55}} & \tablescore{35.7} & \tablescore{25.1} & \tablescore{29.3} & \tablescore{54.5} & \tablescore{38.8} & \tablescore{38.2} & \tablescore{37.0} & \tablescore{34.0} & \tablescore{28.9} \\
        LLaVA-OneVision-72B & \textcolor{tableno}{\ding{55}} & \tablescore{40.2} & \tablescore{43.5} & \tablescore{23.9} & \tablescore{57.6} & \tablescore{37.5} & \tablescore{42.5} & \tablescore{39.9} & \tablescore{32.5} & \tablescore{44.6} \\
        LLaVA-NeXT-Video-72B & \textcolor{tableno}{\ding{55}} & \tablescore{40.9} & \tablescore{48.9} & \tablescore{22.8} & \tablescore{57.4} & \tablescore{35.3} & \tablescore{42.4} & \tablescore{36.7} & \tablescore{35.0} & \tablescore{48.6} \\
        \midrule
        \rowcolor{tablegroup}[0pt][0pt]\multicolumn{11}{@{}l@{}}{\textit{Spatial Reasoning Models}} \\
        SpaceR-7B & \textcolor{tableno}{\ding{55}} & \tablescore{45.5} & \tablescore{57.8} & \tablescore{28.2} & \tablescore{59.9} & \tablescore{47.1} & \tablescore{40.1} & \tablescore{45.4} & \tablescore{33.5} & \tablescore{52.1} \\
        VLM-IE3D-4B~\cite{vlmie3d} & \textcolor{tableno}{\ding{55}} & \tablescore{47.6} & \tablescore{67.5} & \tablescore{38.5} & \tablescore{55.0} & \tablescore{58.7} & \tablescore{47.7} & \tablescore{45.1} & \tablescore{36.6} & \tablescore{31.9} \\
        Spatial-MLLM-4B & \textcolor{tableno}{\ding{55}} & \tablescore{47.0} & \tablescore{65.3} & \tablescore{34.8} & \tablescore{63.1} & \tablescore{45.1} & \tablescore{41.3} & \tablescore{46.2} & \tablescore{33.5} & \tablescore{46.3} \\
        VG LLM-8B & \textcolor{tableno}{\ding{55}} & \tablescore{50.7} & \tablescore{67.9} & \tablescore{37.7} & \tablescore{58.6} & \tablescore{62.0} & \tablescore{46.6} & \tablescore{40.7} & \tablescore{32.4} & \tablescore{59.2} \\
        GeoSR-7B~\cite{geosr} & \textcolor{tableno}{\ding{55}} & \tablescore{51.9} & \tablescore{68.3} & \tablescore{38.7} & \tablescore{57.4} & \tablescore{62.3} & \tablescore{48.7} & \tablescore{44.4} & \tablescore{35.6} & \tablescore{59.5} \\
        \textbf{Stream3D-VLM-4B} & \textcolor{tableyes}{\ding{51}} & \tablescore{55.2} & \tablescore{68.6} & \tablescore{38.4} & \tablescore{65.9} & \tablescore{56.4} & \tablescore{49.9} & \cellcolor{tablesecond}\tablescore{54.3} & \tablescore{42.3} & \tablescore{66.0} \\
        \textbf{Stream3D-VLM-8B} & \textcolor{tableyes}{\ding{51}} & \cellcolor{tablebest}\tablescore{65.9} & \cellcolor{tablebest}\tablescore{72.4} & \cellcolor{tablebest}\tablescore{50.1} & \cellcolor{tablebest}\tablescore{71.5} & \cellcolor{tablebest}\tablescore{68.7} & \cellcolor{tablebest}\tablescore{70.8} & \cellcolor{tablebest}\tablescore{73.3} & \cellcolor{tablebest}\tablescore{46.2} & \multicolumn{1}{>{\columncolor{tablesecond}[\tabcolsep][0pt]}c@{}}{\tablescore{73.8}} \\
        \midrule
        \textbf{StreamReason-4B (ours)} & \textcolor{tableyes}{\ding{51}} & \cellcolor{tablesecond}\tablescore{59.8} & \cellcolor{tablesecond}\tablescore{71.6} & \cellcolor{tablesecond}\tablescore{49.5} & \cellcolor{tablesecond}\tablescore{69.8} & \cellcolor{tablesecond}\tablescore{64.1} & \tablescore{60.6} & \tablescore{48.8} & \tablescore{39.7} & \multicolumn{1}{>{\columncolor{tablebest}[\tabcolsep][0pt]}c@{}}{\tablescore{74.6}} \\
        \bottomrule
    \end{tabular*}
    \endgroup
\end{table*}

\paragraph{Benchmarks and metrics.}
Stream3D-Bench~\cite{stream3dvlm} contains 10,037 questions from 518 videos in the ScanNet, ScanNet++, and ARKitScenes validation splits. Its 29 tasks span backward tracing, realtime perception, and forward response, covering ego-motion estimation, environment measurement, object--camera relations, object temporal order, and object attributes. We use mean relative accuracy for numerical answers, exact match for multiple-choice answers, and GPT-4o judging for open-ended answers. We report average answer score and answer-timing accuracy (ATA), which penalizes responses before or after the earliest answerable moment. Following Stream3D-VLM~\cite{stream3dvlm}, we measure TTFT and E2E latency (\cref{tab:stream3d_results}) from the start of final answer generation to the first token and completion, respectively, excluding feature extraction and preceding streaming decisions. VSI-Bench~\cite{vsibench} evaluates offline spatial reasoning with over 5,000 questions from 288 indoor videos across eight tasks: object counting, absolute distance, object size, room size, relative distance, relative direction, route planning, and appearance order. Numerical and multiple-choice tasks use mean relative accuracy and accuracy, respectively; we report the eight-task mean.

\paragraph{Implementation details.}
StreamReason uses instruction-tuned Qwen2.5-VL with CUT3R as its geometry frontend. All evaluations use 1~FPS inputs, following Stream3D-VLM~\cite{stream3dvlm}. During inference, the entire pipeline, including CUT3R, processes frames strictly causally, using only current and past observations. We run the main experiments on eight NVIDIA H20 GPUs. We freeze both encoders and train the map projections and language model as described in \cref{sec:training}. The map budget is $B_M=3000$, with $L=3$ visit slots per entry and historical weight cap $w_{\max}=8$. We retain valid observations satisfying $1-1/\max(c,1)\geq0.2$, where $c$ is raw geometric confidence, and set the matching threshold to $1/20$ of the joint bounding-box diagonal of the previous map and current valid observations. The map MLP uses two 512-unit hidden layers with SiLU activations.

\begin{figure*}[t]
    \centering
    \includegraphics[width=\textwidth]{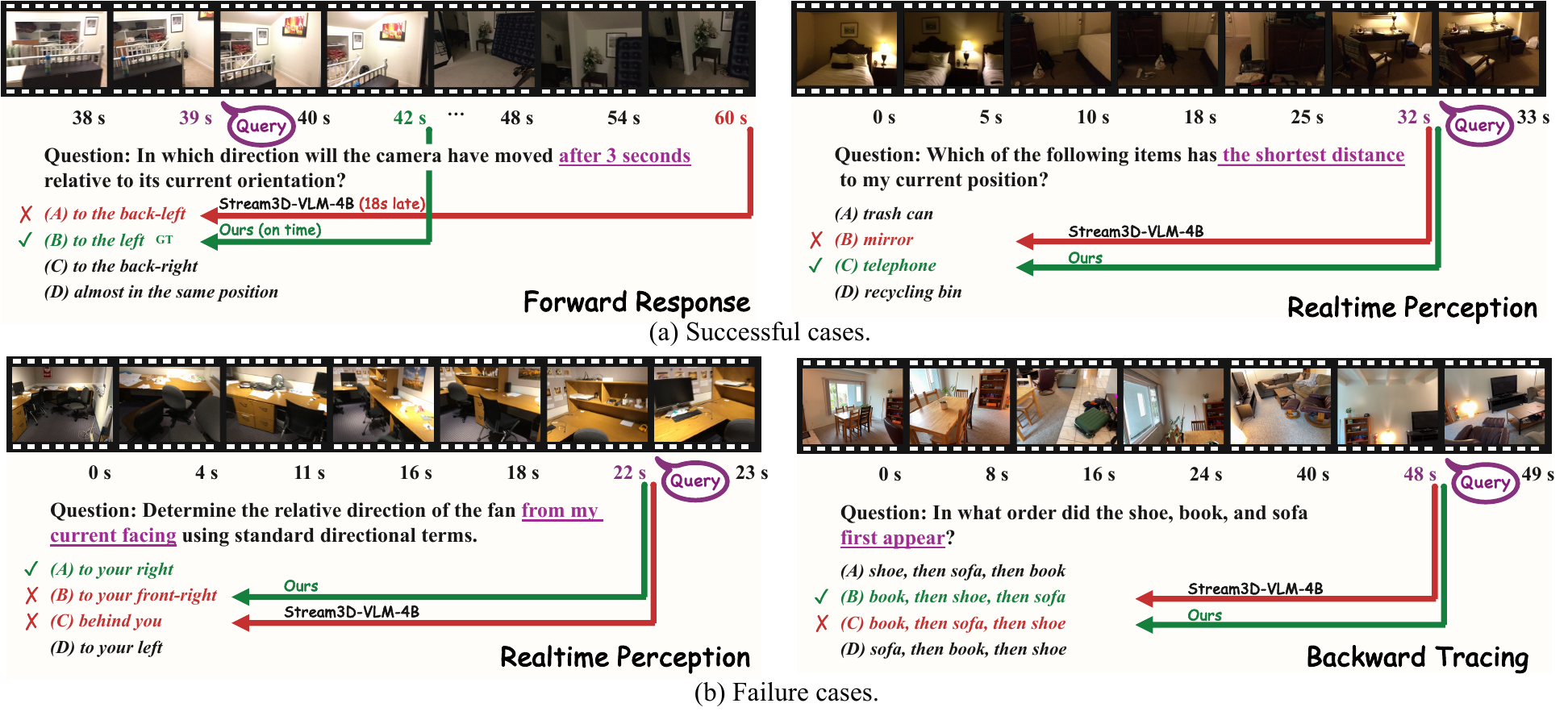}
    \caption{Qualitative comparison of StreamReason-4B and Stream3D-VLM-4B on streaming spatial queries. We show both (a) successful and (b) failure cases involving camera motion, observer-relative spatial relations, and appearance order. Arrows connect each prediction to its response time, showing answer correctness and response timing together.}
    \label{fig:qualitative}
\end{figure*}

\subsection{Main results}
\label{sec:main_results}

\paragraph{Streaming spatial understanding.}
On Stream3D-Bench (\cref{tab:stream3d_results}), StreamReason-4B scores 75.6 with 96.2\% ATA, exceeding the strongest listed baseline, Stream3D-VLM-8B, by 16.8 points and 9.5 percentage points. It leads all nine temporal-mode and answer-type combinations. It also has the lowest reported TTFT, E2E latency, and GPU memory usage among the listed methods. Against Stream3D-VLM-4B, the largest temporal-mode gain is in forward response (+27.0). High ATA indicates responses closer to the earliest answerable moment, consistent with reading accumulated evidence under current viewpoint and temporal context. Gains span all five dimensions (\cref{fig:dimensions}), largest for ego-motion estimation (+25.1) and object--camera relations (+22.6), versus object attributes (+3.8) and object temporal order (+0.4). This pattern is consistent with expressing historical geometry relative to the observer. \Cref{fig:qualitative} compares answer correctness and timing with Stream3D-VLM-4B.

\paragraph{Offline spatial reasoning.}
On the VSI-Bench benchmark, StreamReason-4B scores 59.8 (\cref{tab:vsi_results}), exceeding Stream3D-VLM-4B by 4.6 points. It improves on this baseline across all four numerical tasks and ranks second among listed methods overall and in each numerical task. Its appearance-order score of 74.6 is the highest. These results support reusing earlier views for reasoning about quantities, physical measurements, and observation chronology as the camera moves. With a 4B model, StreamReason exceeds Stream3D-VLM-4B by 4.6 points overall and surpasses Stream3D-VLM-8B on appearance order, demonstrating strong offline spatial reasoning capabilities.

\subsection{Analysis}
\label{sec:analysis}

\subsubsection{Geometric representation and fusion}
\label{sec:ablation_fusion}

\begin{table}[t]
    \centering
    \caption{Ablations of fusion and map readout. BT/RP/FR: backward tracing/realtime perception/forward response; NA/MCA: numerical/multiple-choice answers. Avg.: mean across benchmark groups; bold: ours.}
    \label{tab:fusion_geometry}
    \begingroup
    \footnotesize
    \setlength{\tabcolsep}{2pt}
    \begin{tabular*}{\columnwidth}{@{\extracolsep{\fill}}lccccccc@{}}
        \toprule
        \multirow{2}{*}{Setting} & \multicolumn{4}{c}{Stream3D-Bench} & \multicolumn{3}{c}{VSI-Bench} \\
        \cmidrule(lr){2-5}\cmidrule(lr){6-8}
        & BT & RP & FR & Avg. & NA & MCA & Avg. \\
        \midrule
        Concat+MLP & 60.3 & 61.5 & 63.8 & 61.9 & 56.0 & 46.6 & 51.3 \\
        Cross-attention & 64.9 & 65.0 & 68.8 & 66.2 & 59.2 & 50.0 & 54.6 \\
        Gated fusion & 68.5 & 70.8 & 75.1 & 71.5 & 61.2 & 53.0 & 57.1 \\
        \textbf{Add (ours)} & \textbf{73.5} & \textbf{73.7} & \textbf{79.6} & \textbf{75.6} & \textbf{63.8} & \textbf{55.9} & \textbf{59.8} \\
        \midrule
        Latent geometry & 58.6 & 60.1 & 64.4 & 61.0 & 57.1 & 49.7 & 53.4 \\
        World only & 66.1 & 68.8 & 76.0 & 70.3 & 59.0 & 51.4 & 55.2 \\
        World + raw pose & 71.3 & 69.2 & 77.4 & 72.6 & 61.3 & 54.2 & 57.8 \\
        \textbf{World + rel. geom.} & \textbf{73.5} & \textbf{73.7} & \textbf{79.6} & \textbf{75.6} & \textbf{63.8} & \textbf{55.9} & \textbf{59.8} \\
        \midrule
        Absolute-time encoding & 63.4 & 68.2 & 71.9 & 67.8 & 58.2 & 54.3 & 56.3 \\
        No temporal encoding & 60.2 & 65.1 & 64.7 & 63.3 & 55.6 & 53.9 & 54.8 \\
        \bottomrule
    \end{tabular*}
    \endgroup
\end{table}

With geometric inputs fixed and historical observations fused, we compare elementwise addition (Add), concatenation followed by an MLP (Concat+MLP), cross-attention, and gated fusion (\cref{tab:fusion_geometry}, top block). Add leads every column, exceeding gated fusion by 4.1 and 2.7 points on the Stream3D-Bench and VSI-Bench averages. Gains span all three temporal modes and both answer types.

Semantic and projected geometric terms describe the same map entry. Addition preserves a direct path from accumulated semantics to the output token, while the geometric term supplies spatial and temporal context (\cref{eq:maptoken}). This adds updated context while preserving fused semantics.

We next compare Latent geometry and World only, fixing Add, historical fusion, and temporal encoding (\cref{tab:fusion_geometry}). These variants use latent geometric features and world coordinates, respectively, without additional current-pose inputs. World coordinates improve every metric, raising the Stream3D-Bench and VSI-Bench averages by 9.3 and 1.8 points. A shared spatial reference complements semantics and makes positions across views directly comparable.

\begin{figure*}[t]
    \begin{minipage}[t]{0.48\textwidth}
        \centering
        \includegraphics[width=\linewidth]{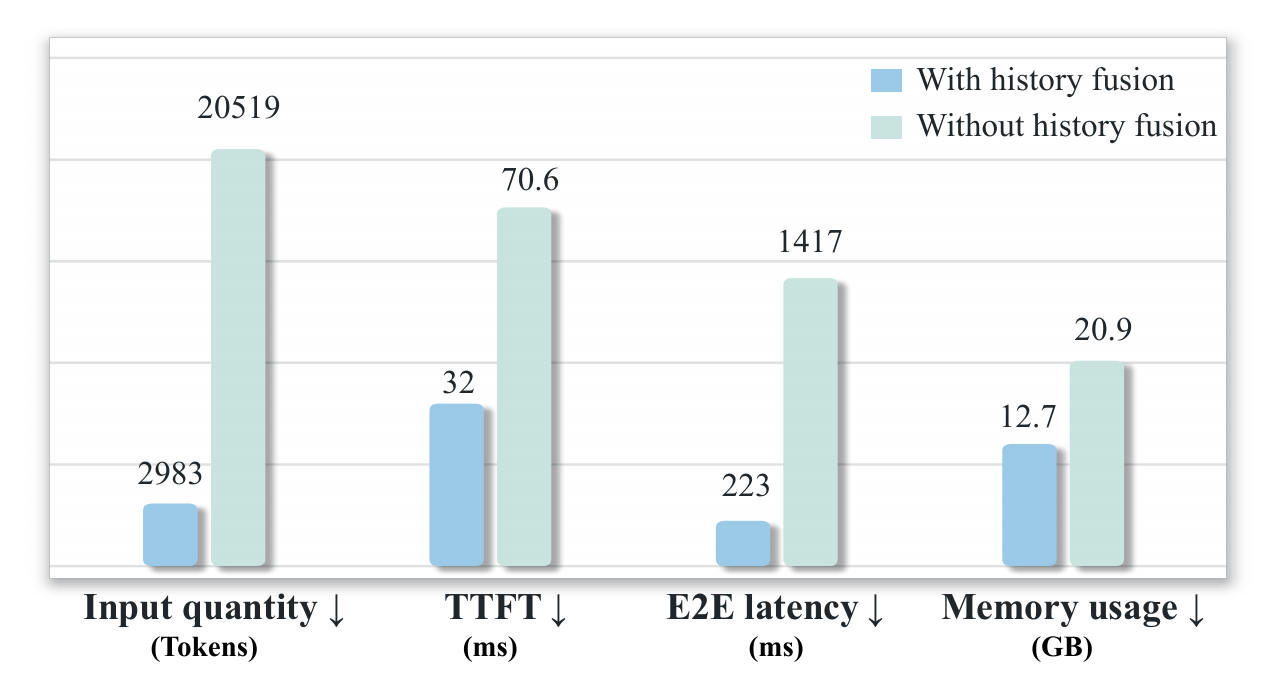}
        \caption{Efficiency with and without history fusion. TTFT, E2E latency, and GPU memory are the same metrics used in \cref{tab:stream3d_results}.}
        \label{fig:history_efficiency}
    \end{minipage}\hfill
    \begin{minipage}[t]{0.48\textwidth}
        \centering
        \includegraphics[width=\linewidth]{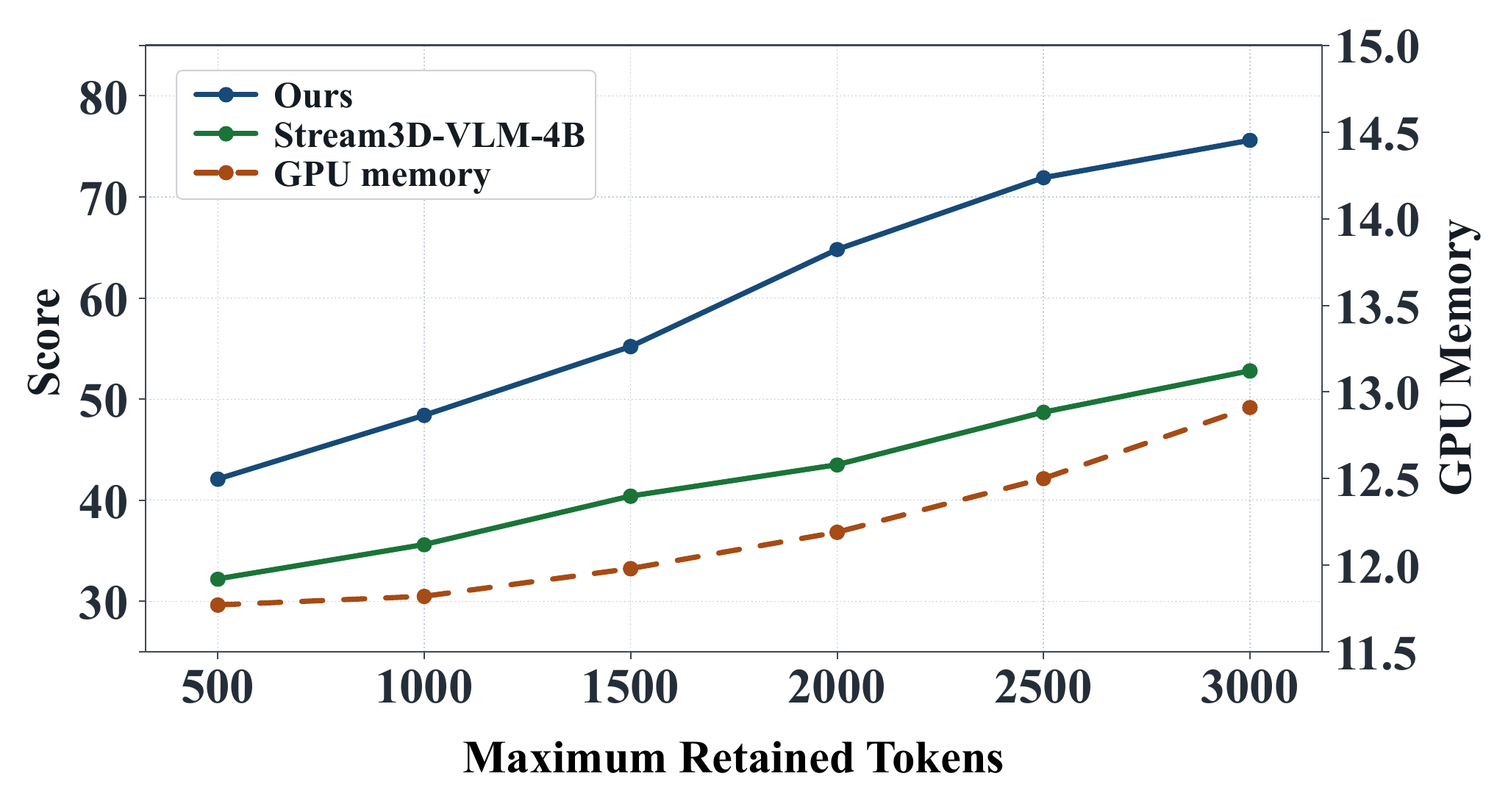}
        \caption{Effect of retained-token capacity on Stream3D-Bench. Solid curves: StreamReason-4B and Stream3D-VLM-4B scores (left axis); dashed curve: GPU memory in GB (right axis).}
        \label{fig:map_capacity}
    \end{minipage}
\end{figure*}

\subsubsection{Observer- and time-conditioned readout}
\label{sec:ablation_readout}
We compare two ways of adding observer information to world coordinates, keeping Add, historical fusion, and temporal encoding fixed. World + raw pose directly supplies the current camera position and orientation, whereas World + relative geometry (ours) explicitly computes each entry's current camera-relative position and distance (\cref{eq:camera,eq:mapfeature}). Our model exceeds raw pose in average score by 3.0 points on Stream3D-Bench and 2.0 on VSI-Bench.

In a stream, camera motion changes a stationary region's direction and distance relative to the observer. Explicit relative geometry presents these relations directly in each map token, alongside the fused semantics of the corresponding region. StreamReason refreshes them for all retained entries, including regions outside the current field of view. This lets successive decisions reuse fused scene semantics while expressing historical observations in the observer's current reference frame. Gains in both streaming and offline modes highlight the value of aligning memory with the current viewpoint.

\paragraph{Temporal encoding.}
With geometry and fusion fixed, we compare relative, absolute-time, and no temporal encoding. The absolute-time variant uses absolute observation timestamps together with the current decision time and question arrival time. Absolute-time encoding improves over no temporal encoding on every metric, but relative encoding further raises the Stream3D-Bench and VSI-Bench averages by 7.8 and 3.5 points. Relative temporal encoding relates observation times to the current time and question arrival, providing explicit temporal cues for using historical spatial information in each decision. Re-encoding updates these cues for entries without new observations.

\begin{table}[t]
    \centering
    \caption{Historical observation retention. All variants except Unfused use a 3,000-token cap. Bold marks each column's best result.}
    \label{tab:history}
    \begingroup
    \footnotesize
    \setlength{\tabcolsep}{2pt}
    \begin{tabular*}{\columnwidth}{@{\extracolsep{\fill}}lccccccc@{}}
        \toprule
        \multirow{2}{*}{History} & \multicolumn{4}{c}{Stream3D-Bench} & \multicolumn{3}{c}{VSI-Bench} \\
        \cmidrule(lr){2-5}\cmidrule(lr){6-8}
        & BT & RP & FR & Avg. & NA & MCA & Avg. \\
        \midrule
        Unfused & 65.5 & 68.2 & 68.6 & 67.4 & 58.6 & 52.0 & 55.3 \\
        \midrule
        Recent window & 55.2 & \textbf{78.3} & 65.7 & 66.4 & 42.6 & 47.4 & 45.0 \\
        Uniform sampling & 67.1 & 70.9 & 70.3 & 69.4 & 54.1 & \textbf{57.3} & 55.7 \\
        \textbf{Fused (full)} & \textbf{73.5} & 73.7 & \textbf{79.6} & \textbf{75.6} & \textbf{63.8} & 55.9 & \textbf{59.8} \\
        \bottomrule
    \end{tabular*}
    \endgroup
\end{table}

\subsubsection{History retention and fusion efficiency}
\label{sec:ablation_history}
Fixing Add, world coordinates, and observer-relative geometry, we compare Unfused, which retains all historical frames, with the fused map and two sampling variants capped at 3,000 tokens (\cref{tab:history}). All variants are retrained for this comparison. Recent window keeps the latest frames; Uniform sampling spans the history, including its endpoints. The sampling variants select whole frames within the cap after validity and confidence filtering. Selection is updated at each decision with the same observer-relative geometry and temporal encoding. Actual input lengths may differ.

The fused map improves on Unfused across all metrics and leads both sampling variants in Backward Tracing and Forward Response. Geometric association consolidates repeated observations into shared spatial entries while preserving accumulated semantics and compact temporal records. This organization makes earlier scene information reusable at subsequent decisions, allowing the model to relate past evidence to the current viewpoint and query context for spatial reasoning.

Fusion reduces the average map input by 85.5\% and E2E latency from 1,417 to 223\,ms, alongside lower TTFT and GPU memory usage (\cref{fig:history_efficiency}). In streaming inference, the accumulated map is read at successive decisions, so reducing redundant observations also reduces the input processed repeatedly. The measured latency and memory savings support historical fusion as a practical way to preserve access to past evidence under limited resources.

\subsubsection{Map capacity under resource constraints}
\label{sec:ablation_capacity}
Applications such as augmented reality (AR) and wearable assistants require persistent spatial context within limited memory budgets. To examine this trade-off, we vary map capacity from 500 to 3,000 tokens on an RTX 4090 (\cref{fig:map_capacity}). StreamReason-4B outperforms Stream3D-VLM-4B at every budget; at 1,500 tokens, it exceeds the baseline at 3,000, indicating more effective use of retained context. Increasing capacity improves both models' scores but raises GPU memory usage, allowing the map budget to balance scene context and memory cost. Future work could explore adaptive memory retention and updates for longer streams to support continuous spatial understanding.

\section{Conclusion}
\label{sec:conclusion}

StreamReason couples a capacity-limited world-frame map with observer- and time-conditioned readout. The map fuses repeated observations independently of the question, retaining visual semantics, world positions, and temporal records. Readout re-encodes this persistent state relative to the current camera and temporal context, including regions no longer visible. This separation makes accumulated spatial knowledge reusable as the observer moves and the temporal context changes, connecting persistent scene context with the requirements of each decision. StreamReason-4B achieves strong streaming performance on Stream3D-Bench and competitive offline reasoning on VSI-Bench. Ablations support additive fusion, observer-relative geometry, and relative temporal encoding. History fusion reduces redundant input and inference latency, while compact memory supports effective reasoning under constrained token budgets. Adaptive memory selection could balance persistent context with new observations.

\FloatBarrier
{
    \small
    \bibliographystyle{ieeenat_fullname}
    \bibliography{main}
}
\end{document}